\documentclass[11pt]{article}

\usepackage[final]{acl}

\usepackage{times}
\usepackage{latexsym}

\usepackage[T1]{fontenc}

\usepackage[utf8]{inputenc}

\usepackage{microtype}

\usepackage{inconsolata}

\usepackage{graphicx}

\usepackage{graphicx} 
\usepackage{amsmath}
\usepackage{algorithm}
\usepackage{algpseudocode}
\usepackage{booktabs}
\usepackage{tabularx}
\usepackage{array}
\usepackage{makecell}
\usepackage{booktabs}
\usepackage{tabularx}
\usepackage{array}
\usepackage{amssymb}
\usepackage{enumitem}
\usepackage{tcolorbox}
\usepackage{multirow}
\usepackage[absolute,overlay]{textpos}

\title{DualBO: Diversity-Aware Candidate Generation and Semantics-Behavior Coupled Bayesian Optimization for Prompt Search}

\author{
  \textbf{Ruotian Wu\textsuperscript{1,2}},
  \textbf{Ahmad Rashid\textsuperscript{1,2}},
  \textbf{Syed Shariyar Murtaza\textsuperscript{3}},
  \\
  \textbf{Utkarsh Soni\textsuperscript{3}},
  \textbf{Eugene Wen\textsuperscript{3}},
  \textbf{Pascal Poupart\textsuperscript{1,2}}
  \\
  \\
  \textsuperscript{1}University of Waterloo,
  \textsuperscript{2}Vector Institute,
  \textsuperscript{3}Manulife
  \\
  {\small
    \textbf{Correspondence:}     \href{mailto:r82wu@uwaterloo.ca}{r82wu@uwaterloo.ca},
    \href{mailto:syed_shariyar_murtaza@manulife.ca}{syed\_shariyar\_murtaza@manulife.com}
  }
}

\begin{document}

\maketitle
\begin{textblock*}{18cm}(1.5cm,28.5cm) 
\centering
\footnotesize
   Proceedings of 20th Conference of the European Chapter of the Association for Computational Linguistics (EACL): Main Track 
   \\ March 9-14, 2027, ©2027 Association for Computational Linguistics
\end{textblock*}
\begin{abstract}
Black-box prompt optimization is limited by both the quality of generated candidates and the reliability of candidate selection. Direct reflection-based rewriting often produces similar local variants, restricting the search space available to the optimizer. Meanwhile, Bayesian optimization (BO) based only on prompt behavior over a small minibatch can exhibit high posterior uncertainty when observations are sparse. We present \textbf{DualBO}, a prompt-search framework that addresses both limitations. First, staged strategy-oriented generation proposes distinct rewriting strategies before instantiating them as prompt candidates, reducing average pairwise F1 from 0.68 to 0.32. Second, a dual-view Gaussian Process surrogate combines task-grounded correctness vectors with semantic prompt embeddings for more stable candidate selection. Experiments over 10 runs on ETHOS, ARC, MMLU-Pro, and HotpotQA show that DualBO consistently outperforms behavior-only and semantic-only BO and is competitive with reflection-based optimizers while using substantially fewer model calls.  Code for our work is available at: https://github.com/manulife-ai/dualbo.
\end{abstract}
\section{Introduction}

Large language models (LLMs) are highly sensitive to prompt design, and small changes in instruction wording can substantially affect downstream performance \cite{wang2023largelanguagemodelszeroshot,amatriain2024promptdesignengineeringintroduction}. Automatic prompt optimization is therefore important in black-box settings where models are accessible only through APIs and gradients are unavailable
\cite{wang2025sequentialoptimallearningapproach}.
The problem is challenging because prompt evaluation is expensive, the search space is discrete and language-structured, and observations can be noisy under limited evaluation budgets \cite{zhou2023largelanguagemodelshumanlevel,lester2021powerscaleparameterefficientprompt}.

Existing prompt optimizers commonly generate candidates by directly rewriting a current prompt using task errors or textual reflection \cite{pryzant2023automaticpromptoptimizationgradient,shinn2023reflexionlanguageagentsverbal}. Although effective for local refinement, this process can produce candidates with similar wording and decision rules. Repeated rewriting may therefore concentrate the search around a narrow prompt family. This is especially restrictive for candidate-based optimizers: even a strong selector cannot discover a useful prompt direction that is absent from its candidate pool.

BO provides an efficient mechanism for selecting among generated prompts. It fits a surrogate model to previously evaluated candidates and uses an acquisition rule to decide which prompt should receive expensive downstream evaluation \cite{brochu2010tutorialbayesianoptimizationexpensive,snoek2012practicalbayesianoptimizationmachine,Rasmussen2006Gaussian}. BO-LLM represents prompts using correctness vectors on a controlled minibatch, aligning prompt similarity with downstream behavior \cite{ballew2025llmbasedbayesianoptimization}. However, when the minibatch and number of observations are small, these vectors can provide unstable similarity estimates and lead to high posterior uncertainty.

We propose \textbf{DualBO}, which addresses candidate generation and candidate selection jointly. Its staged generator first proposes qualitatively different rewriting strategies and then instantiates each strategy as a prompt candidate. This reduces average pairwise F1 among generated candidates from 0.68 to 0.32. Its dual-view GP surrogate then combines behavioral correctness vectors with semantic prompt embeddings. The semantic view provides a smoother early-stage signal, while the behavioral view maintains alignment with the downstream objective.

Our contributions are:
\begin{itemize}[noitemsep,topsep=2pt]
    \item We introduce staged strategy-oriented generation, which broadens the candidate pool by separating rewriting-strategy proposal from prompt instantiation.
    \item We propose a dual-view GP surrogate that combines semantic and behavior-grounded prompt representations with a time-dependent weighting schedule.
    \item Across four tasks, two model backbones, and 10 runs, DualBO improves over behavior-only and semantic-only BO, reduces surrogate variance, and remains more sample-efficient than reflection-based optimizers.
\end{itemize}

\section{Related Work}

\subsection{Prompt Generation and Refinement}
ProTeGi improves prompts using textual gradients and beam search \cite{pryzant2023automaticpromptoptimizationgradient}, while Reflexion uses verbal feedback for iterative self-improvement \cite{shinn2023reflexionlanguageagentsverbal}. These methods demonstrate the effectiveness of local natural-language refinement, but candidates generated from the same prompt and error feedback may remain closely related.

Other methods encourage broader exploration. EvoPrompt applies evolutionary mutation and crossover to a population of prompts \cite{guo2023evoprompt}, while PromptBreeder evolves both task prompts and the mutation prompts used to transform them \cite{fernando2023promptbreederselfreferentialselfimprovementprompt}. Our method shares the motivation of increasing exploration but uses a lighter two-stage procedure: it dynamically proposes distinct task-specific rewriting strategies and instantiates them as candidates within each BO round.

\subsection{Bayesian Optimization for Prompt Search}
InstructZero performs BO in a latent soft-prompt space and maps optimized vectors to natural-language instructions \cite{chen2023instructzeroefficientinstructionoptimization}. HbBoPs combines structural prompt representations with deep-kernel BO and multi-fidelity evaluation \cite{schneider2025hyperbandbasedbayesianoptimizationblackbox}. Other work has studied BO for prompt optimization and optimization directly in language space  \cite{sabbatella2023bayesianapproachpromptoptimization, kang2026textbobayesianoptimizationlanguage}. The work most closely related to ours is \textbf{BO-LLM} \citep{ballew2025llmbasedbayesianoptimization}. BO-LLM applies Bayesian optimization directly to prompt search, representing each prompt by a correctness vector on a controlled minibatch and fitting a GP surrogate over these behavior-grounded representations. This is appealing because the surrogate is tied directly to the downstream task behavior.

However, BO-LLM relies only on behavior-based signals. When the control minibatch is small, correctness vectors can be noisy, and early-round posterior variance can remain high.

\subsection{Positioning of Our Method}
Prior work commonly focuses on either generating stronger candidates or selecting candidates more efficiently. DualBO combines both components. Staged generation expands the candidate space presented to the optimizer, while the dual-view surrogate improves selection within that space. Unlike population-based evolutionary methods, it operates with a fixed small candidate set at each BO round and does not maintain or evolve a large prompt population.

\section{Methodology}

\subsection{Problem Setup}

Let $\mathcal{P}$ denote the discrete space of candidate prompts for a downstream task, and let $f(p)$
denote the unknown black-box performance of prompt $p \in \mathcal{P}$ on that task. Here, $f(p)$ denotes the underlying task performance, estimated during optimization using observations on $B_{\alpha}$. Evaluating $f(p)$ requires querying an LLM through an API and is therefore expensive. Our goal is to identify a high-performing prompt under a limited evaluation budget.

As in standard Bayesian optimization, we maintain a set of evaluated prompts
\[
\mathcal{D}_t = \{(p_i, y_i)\}_{i=1}^{n_t},
\]
where $y_i$ is the observed performance of prompt $p_i$. At each iteration, the optimizer uses a surrogate model fit to $\mathcal{D}_t$ to estimate the performance of unevaluated prompt candidates and to guide the next query.

\subsection{System Architecture}

\begin{figure*}[t]
\centering
    \scalebox{0.24}{\includegraphics{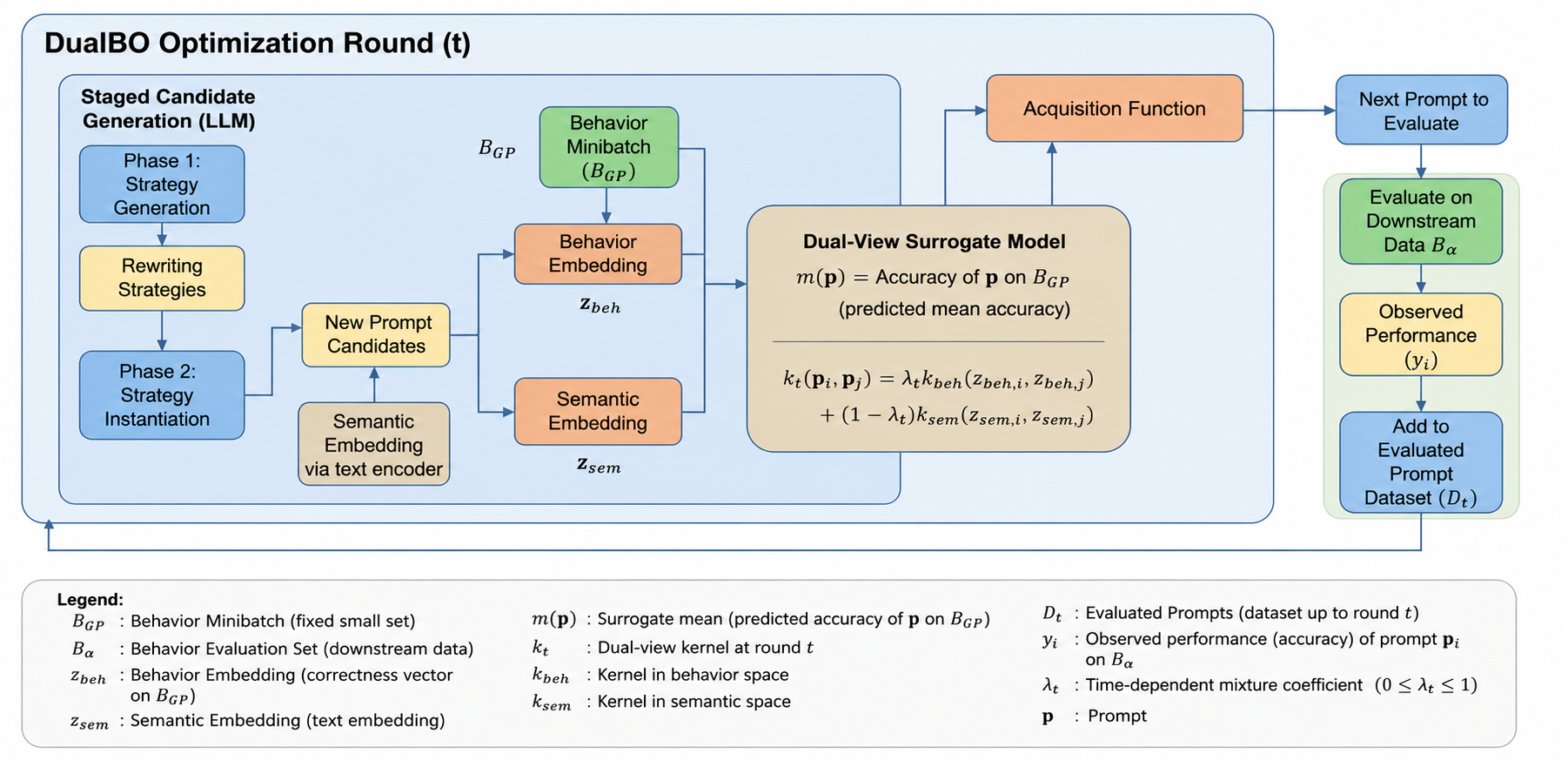}}
    \caption{Overall architecture of DualBO. At each optimization round, \textbf{staged candidate generation} proposes a set of prompt candidates based on previously evaluated prompts. Each candidate is mapped into two complementary views: a \textbf{behavior embedding}, obtained by evaluating the prompt on the controlled minibatch $B_{\mathrm{GP}}$, and a \textbf{semantic embedding}, obtained directly from the prompt text. These two embeddings are combined by the \textbf{surrogate model}, which estimates the utility of each candidate and selects the \textbf{next prompt to evaluate}. The selected prompt is then evaluated on the downstream \textbf{evaluation data} $B_{\alpha}$, producing an observed performance signal. This evaluated prompt is added to the pool of \textbf{evaluated prompts}, which is then used to guide the next round of staged candidate generation.}
    \label{fig:architecture}
\end{figure*}

Figure~\ref{fig:architecture} summarizes the DualBO pipeline. At each round, staged candidate generation proposes prompt candidates, each of which is mapped to a behavioral representation through the controlled minibatch $B_{\mathrm{GP}}$ and to a semantic representation through prompt encoding; the surrogate model combines both views to select the next prompt for evaluation on $B_{\alpha}$, and the resulting observation is fed back into the next round. The full algorithm is provided in Appendix~\ref{app:dual_view_alg}.

\subsection{Staged Strategy-Oriented Generation}

BO can only select from the candidate set it receives. Directly generating several rewrites from the same prompt and reflection examples may produce minor variations of one dominant solution. We instead divide generation into two stages.

In Stage 1, the LLM proposes $C$ distinct rewriting strategies:
\[
\mathcal{S}_t=\{s_t^{(1)},\ldots,s_t^{(C)}\}.
\]

Each strategy describes a different functional direction, such as revising the decision rule, handling ambiguity, changing the reasoning order, or tightening the output format.

In Stage 2, each strategy is independently instantiated as one prompt:
\[
p_t^{(c)}
=
\mathrm{Instantiate}
\left(p_{\mathrm{base}},s_t^{(c)},\mathcal{R}_t\right),
\]
where $\mathcal{R}_t$ denotes the available reflection examples. The candidate set is
\[
\mathcal{C}_t=\{p_t^{(1)},\ldots,p_t^{(C)}\}.
\]
The intermediate strategy variable encourages candidates to differ in functional design rather than only in wording. This procedure is related to diversity-oriented evolutionary prompt optimization, but is designed as a lightweight generator for a small BO candidate pool. Table~\ref{tab:staged_generation_example} shows an example, with additional prompts provided in Appendix~\ref{app:prompt_ex}.

\subsection{Dual-View Prompt Representation}

A central design choice in BO-based prompt search is how to represent prompts for surrogate modeling. Existing methods have typically focused on either structural prompt representations or behavior-grounded representations. We instead represent each prompt using two complementary views.

\paragraph{Behavioral view.}
Following the intuition of BO-LLM, we compute a correctness vector for each prompt on a fixed controlled minibatch $B_{\mathrm{GP}}$. Let
$$
z_p^{\mathrm{beh}} \in \mathbb{R}^{m}
$$
denote the resulting behavioral representation, where $m = |B_{\mathrm{GP}}|$. Each entry corresponds to the prediction correctness produced by prompt $p$ on a control example. This view captures how the prompt behaves on actual task instances and is therefore closely tied to downstream performance.

\paragraph{Semantic view.}
We also compute a semantic embedding of the prompt text itself. Let
$$
z_p^{\mathrm{sem}} \in \mathbb{R}^{d}
$$
denote the prompt embedding obtained from an external text semantic encoder. This semantic view captures linguistic meaning, instruction style, and semantic similarity between prompts.

Our key hypothesis is that these two views are complementary. The behavioral view is more task-aligned but can be unstable when based on limited observations, whereas the semantic view can regularize the surrogate when data are sparse or noisy. As an ablation baseline, we also consider a semantic-only BO variant, denoted as SemBO, where the surrogate kernel is defined solely on prompt embeddings.

\paragraph{Why the Semantic View Reduces Early-Stage Surrogate Variance.}

A key motivation for the semantic view is to reduce posterior uncertainty when the behavioral signal is weak. In early optimization rounds, only a small number of prompts have been evaluated, and each prompt is represented using correctness values on a limited controlled minibatch. In this setting, behavioral observations can be very unstable.

A representative scenario is the following. Early in the search, the optimizer encounters two candidate prompts that express essentially the same instruction semantics and are intended to capture the same decision rule. However, because they are evaluated on a minibatch, the prompts may differ on a few borderline or ambiguous examples, which leads to different correctness vectors. A behavior-only kernel may then treat these prompts as weakly related, even though they clearly belong to the same semantic region of prompt space. As a result, a new candidate that is semantically similar to them may still receive high posterior variance simply because the observed behavioral evidence is sparse. The semantic view provides a smoother notion of prompt similarity. If two prompts express similar label definitions, decision criteria, or output constraints, then the semantic kernel can still assign them substantial similarity even when their correctness vectors differ. 

By combining the semantic and behavioral kernels, the dual-view surrogate avoids relying exclusively on sparse correctness patterns and can propagate information more reliably across semantically related prompt candidates. This effect is especially important in early rounds, where posterior variance can otherwise dominate the acquisition signal. The resulting surrogate is both smoother and more task-aligned than a purely semantic or purely behavioral alternative.

\subsection{Dual-View Gaussian Process Surrogate}

We model the latent prompt-performance function with a Gaussian Process:
\[
f(p) \sim \mathcal{GP}(m(p), k(p,p')).
\]

The mean function can be defined as the behavior-based mean derived from the control minibatch:
\[
m(p) = \mathrm{Acc}_{B_{\mathrm{GP}}}(p),
\]
where $\mathrm{Acc}_{B_{\mathrm{GP}}}(p)$ is the prompt's empirical accuracy on the control set. This follows the intuition that prompts that already perform well on the control minibatch should receive a stronger prior estimate.

The key design choice is the covariance function. We define a dual-view kernel as
$$
\begin{aligned}
k_t(p_i,p_j)
&=
\lambda_t \, k_{\mathrm{beh}}\!\left(z_{p_i}^{\mathrm{beh}}, z_{p_j}^{\mathrm{beh}}\right) \\
&\quad + (1-\lambda_t)\, k_{\mathrm{sem}}\!\left(z_{p_i}^{\mathrm{sem}}, z_{p_j}^{\mathrm{sem}}\right)
\end{aligned}
$$
where $k_{\mathrm{beh}}$ and $k_{\mathrm{sem}}$ are kernels defined on the behavioral and semantic representations, respectively, and $\lambda_t \in [0,1]$ is a time-dependent mixture coefficient.

In this work we instantiate both components with radial basis function (RBF) kernels:
\[
k_{\mathrm{beh}}(p_i,p_j)
=
\exp\!\left(
-\frac{
\|z_{p_i}^{\mathrm{beh}} - z_{p_j}^{\mathrm{beh}}\|^2
}{
2\ell_{\mathrm{beh}}^2
}
\right),
\]
\[
k_{\mathrm{sem}}(p_i,p_j)
=
\exp\!\left(
-\frac{
\|z_{p_i}^{\mathrm{sem}} - z_{p_j}^{\mathrm{sem}}\|^2
}{
2\ell_{\mathrm{sem}}^2
}
\right),
\]
where $\ell_{\mathrm{beh}}$ and $\ell_{\mathrm{sem}}$ are length-scale hyperparameters.

The additive form is chosen for robustness. It allows the surrogate to treat two prompts as related if they are similar in task behavior, in semantic form, or in both.

\subsection{Dynamic Transition from Semantic Prior to Behavioral Evidence}

The relative usefulness of the two views changes over time. Early in optimization, only a small number of prompts have been evaluated, and behavior-based similarity computed from a limited minibatch may be noisy. As more objective evaluations are collected, we heuristically increase the behavioral kernel's weight to emphasize task-grounded similarity.

To capture this intuition, we let the mixture coefficient depend on the iteration:
\[
\lambda_t = \min\left(1, \frac{t}{T_0}\right),
\]
where $T_0$ is a transition hyperparameter. When $t$ is small, the semantic component receives more weight; as $t$ increases, the behavioral component gradually dominates.

\begin{table*}[h]
\centering
\small
\setlength{\tabcolsep}{6pt}
\renewcommand{\arraystretch}{1.15}
\begin{tabular}{p{2.6cm} p{0.72\textwidth}}
\toprule
\textbf{Component} & \textbf{Content} \\
\midrule

\textbf{Original Prompt} &
\texttt{"Answer the question using the provided context only. Return just the final answer phrase, with no explanation."} \\

\textbf{Stage 1 Response} &
\texttt{\{"strategies":[} \\
& \textcolor{red}{\texttt{"Require extracting the exact answer span from the relevant passage before responding; do not infer from partial name matching or general knowledge."}} \\
& \textcolor{blue}{\texttt{"Add a rule to prefer the entity explicitly described in context over similarly named or related people, especially when multiple names share a first name or surname."}} \\
& \texttt{...]\}} \\

\textbf{Stage 2 Response} &
\texttt{\{"prompts":[} \\
& \textcolor{red}{\texttt{"Use only the provided context passages to answer the question. First, find the single passage that directly contains the answer, then copy the exact answer span from that passage. Do not use partial name matching, outside knowledge, or inference from similar entities. Return only the copied answer as JSON under the key `answer'."}} \\
& \textcolor{blue}{\texttt{"Answer the question strictly from the context. If more than one person or entity has a similar name, choose only the one explicitly described by the relevant sentence in the passage. Do not mix details from different entries or rely on shared surnames, first names, or related people. Return the final answer only as JSON with the key `answer'."}} \\
& \texttt{...]\}} \\

\bottomrule
\end{tabular}
\caption{Example of staged candidate generation. Stage 1 proposes diverse rewriting strategies, and Stage 2 instantiates them into concrete prompt candidates. The red and blue entries illustrate how different strategies lead to different rewritten prompts.}
\label{tab:staged_generation_example}
\end{table*}

The intuition is that strategy-oriented rewriting explicitly encourages exploration across different prompt families. As a result, the generated candidate pool covers a broader region of the prompt search space. This broader coverage is especially beneficial in our setting because the surrogate can only select from the candidate prompts it is given. A more diverse candidate pool therefore increases the probability that BO explores promising but previously underrepresented prompt regions.

This staged design has a practical advantage over local editing: because strategies can vary across rounds, the candidate generator is less tied to a fixed paraphrase neighborhood and may explore broader prompt families over time.

\subsection{Thompson Sampling for Prompt Selection}

Given the surrogate posterior at iteration $t$, we generate a candidate set $\mathcal{C}_t$ using a staged LLM-based prompt expansion mechanism. We then use Thompson Sampling to choose the next prompt to evaluate.

Specifically, we sample a function
\[
\tilde{f}_t \sim p(f \mid \mathcal{D}_t)
\]
from the GP posterior and select
\[
p_t = \arg\max_{p \in \mathcal{C}_t} \tilde{f}_t(p).
\]

The selected prompt is evaluated on the optimization subset $B_{\alpha}$, and the observed performance is added to the dataset:
\[
\mathcal{D}_{t+1} = \mathcal{D}_t \cup \{(p_t, y_t)\}.
\]

By sampling coherent posterior functions rather than applying a deterministic optimism bonus, Thompson Sampling can encourage broader and more natural exploration of the prompt space.

\section{Experiments}

\subsection{Experimental Setup}

\paragraph{Datasets.}
We evaluate our method \textbf{(DualBO)} on four datasets covering classification, multiple-choice reasoning, and open-domain question answering:
\textbf{ETHOS} \citep{Mollas_2022}, \textbf{ARC} \citep{clark2018thinksolvedquestionanswering}, \textbf{MMLU-Pro} \citep{wang2024mmluprorobustchallengingmultitask}, and \textbf{HotpotQA} \citep{yang2018hotpotqadatasetdiverseexplainable}. For each dataset, we use a seed to control the sampling of the minibatch and evaluation set.

\paragraph{Models.}
We conduct experiments with two backbone models:
\textbf{GPT-5.4-mini} and \textbf{DeepSeek V3.2}.

\paragraph{Baselines.}
We compare the following prompt optimization methods:
(1) \textbf{DualBO (ours)}: semantic--behavior coupled BO; (2) \textbf{BO-LLM} \citep{ballew2025llmbasedbayesianoptimization}: behavior-only BO; (3) \textbf{SemBO} BO using semantic-only representation of prompt candidates. In contrast to BO-LLM which uses the behavior view of DualBO, SemBO uses only the semantic view. (4) \textbf{Reflexion} \citep{shinn2023reflexionlanguageagentsverbal}: reflection-based iterative prompt rewriting; (5) \textbf{ProTeGi} \citep{pryzant2023automaticpromptoptimizationgradient}: textual-gradient-based prompt editing.

\paragraph{Experimental Settings.}
We use a fixed control minibatch $B_{\mathrm{GP}}$ of 64 examples to construct behavioral representations and an optimization subset $B_{\alpha}$ of 256 examples to obtain search feedback. Search runs for 10 rounds with five candidates per round. Final performance is measured on an independent held-out test set of 256 examples that is never used during prompt optimization. Additional hyperparameters are listed in Table~\ref{tab:hyperparameters}.

\subsection{Main Results}
Tables~\ref{tab:main_results} reports the main results. DualBO achieves the strongest result among BO-based methods in every setting. On GPT-5.4-mini, it obtains the highest accuracy on ETHOS, ARC, and HotpotQA, while Reflexion performs best on MMLU-Pro. On DeepSeek-V3.2, DualBO achieves the highest mean result on all four datasets.

At an unadjusted threshold of $p<0.05$, Table~\ref{tab:wilcoxon_comparison} indicates improvements in all DeepSeek-V3.2 comparisons. For GPT-5.4-mini, improvements meet this threshold on ETHOS, ARC, and HotpotQA; on MMLU-Pro, only the comparison with SemBO does so ($p=0.019$), whereas the comparison with BO-LLM does not ($p=0.557$). These unadjusted tests are interpreted as exploratory evidence.

\begin{table*}[t]
\centering
\setlength{\tabcolsep}{3.5pt}
\renewcommand{\arraystretch}{1.08}
\begin{tabular}{llcccc}
\toprule
\textbf{Model} & \textbf{Method}
& \textbf{ETHOS}
& \textbf{ARC}
& \textbf{MMLU-Pro}
& \textbf{HotpotQA} \\
\midrule
\multirow{5}{*}{\makecell[l]{GPT-5.4-\\mini}}
& Reflexion
& 0.88 $\pm$ 0.04
& 0.95 $\pm$ 0.02
& \textbf{0.59 $\pm$ 0.05}
& 0.65 $\pm$ 0.03 / 0.78 $\pm$ 0.01 \\
& ProTeGi
& 0.84 $\pm$ 0.03
& 0.94 $\pm$ 0.03
& 0.58 $\pm$ 0.06
& 0.68 $\pm$ 0.04 / \textbf{0.80 $\pm$ 0.01} \\
& SemBO
& 0.86 $\pm$ 0.02
& 0.94 $\pm$ 0.01
& 0.51 $\pm$ 0.04
& 0.61 $\pm$ 0.02 / 0.74 $\pm$ 0.02 \\
& BO-LLM
& 0.88 $\pm$ 0.01
& 0.95 $\pm$ 0.01
& 0.55 $\pm$ 0.05
& 0.66 $\pm$ 0.01 / 0.78 $\pm$ 0.01 \\
& \textbf{DualBO}
& \textbf{0.93 $\pm$ 0.02}
& \textbf{0.98 $\pm$ 0.02}
& 0.57 $\pm$ 0.04
& \textbf{0.72 $\pm$ 0.03} / 0.79 $\pm$ 0.01 \\
\midrule
\multirow{5}{*}{\makecell[l]{DeepSeek-\\V3.2}}
& Reflexion
& 0.88 $\pm$ 0.03
& 0.92 $\pm$ 0.02
& 0.64 $\pm$ 0.02
& 0.61 $\pm$ 0.08 / 0.73 $\pm$ 0.03 \\
& ProTeGi
& 0.84 $\pm$ 0.03
& 0.91 $\pm$ 0.03
& 0.66 $\pm$ 0.05
& 0.62 $\pm$ 0.06 / 0.75 $\pm$ 0.04 \\
& SemBO
& 0.84 $\pm$ 0.03
& 0.94 $\pm$ 0.01
& 0.58 $\pm$ 0.03
& 0.60 $\pm$ 0.04 / 0.74 $\pm$ 0.04 \\
& BO-LLM
& 0.85 $\pm$ 0.02
& 0.92 $\pm$ 0.01
& 0.63 $\pm$ 0.02
& 0.58 $\pm$ 0.02 / 0.74 $\pm$ 0.02 \\
& \textbf{DualBO}
& \textbf{0.91 $\pm$ 0.02}
& \textbf{0.96 $\pm$ 0.02}
& \textbf{0.71 $\pm$ 0.03}
& \textbf{0.66 $\pm$ 0.03 / 0.78 $\pm$ 0.02} \\
\bottomrule
\end{tabular}
\caption{Main comparison of prompt optimization methods on GPT-5.4-mini and DeepSeek-V3.2. For HotpotQA, we report accuracy/token-wise F1; for all other tasks, we report accuracy. Values are means and standard errors over 10 independent runs.}
\label{tab:main_results}
\end{table*}

\begin{table*}[t]
\centering
\setlength{\tabcolsep}{5pt}
\renewcommand{\arraystretch}{1.08}
\begin{tabular}{llcccc}
\toprule
\textbf{Model} & \textbf{Comparison}
& \textbf{ETHOS}
& \textbf{ARC}
& \textbf{MMLU-Pro}
& \textbf{HotpotQA} \\
\midrule
\multirow{4}{*}{\makecell[l]{GPT-5.4-\\mini}}
& DualBO vs.\ Reflexion
& 0.002 & 0.019 & \textbf{0.160} & 0.004 \\
& DualBO vs.\ ProTeGi
& 0.002 & 0.010 & \textbf{0.695} & 0.010 \\
& DualBO vs.\ SemBO
& 0.002 & 0.004 & 0.019 & 0.002 \\
& DualBO vs.\ BO-LLM
& 0.002 & 0.014 & \textbf{0.557} & 0.004 \\
\midrule
\multirow{4}{*}{\makecell[l]{DeepSeek-\\V3.2}}
& DualBO vs.\ Reflexion
& 0.014 & 0.002 & 0.004 & 0.014 \\
& DualBO vs.\ ProTeGi
& 0.009 & 0.002 & 0.037 & 0.049 \\
& DualBO vs.\ SemBO
& 0.002 & 0.049 & 0.002 & 0.002 \\
& DualBO vs.\ BO-LLM
& 0.002 & 0.002 & 0.002 & 0.002 \\
\bottomrule
\end{tabular}
\caption{Two-sided paired Wilcoxon signed-rank test $p$-values comparing DualBO with each baseline over 10 independent runs. Bold values are not significant with $p>0.05$. For HotpotQA, tests are conducted on accuracy.}
\label{tab:wilcoxon_comparison}
\end{table*}

\subsection{Candidate Generation Analysis}
Table~\ref{tab:component_ablation} examines the incremental contributions of the surrogate and generator. Adding the semantic view improves accuracy from 0.86 to 0.90, while staged generation further increases it to 0.93.

We measure candidate redundancy using average pairwise F1 and embedding cosine similarity within each round. Staged generation reduces these metrics from 0.68 to 0.32 and from 0.89 to 0.76, respectively. To assess strategic differences beyond surface similarity, an LLM judge scores all $\binom{5}{2}=10$ candidate pairs per round on a 0--3 scale, excluding purely stylistic changes. The mean strategic-diversity score increases from 1.5 for direct reflection rewriting to 2.1 for staged generation, providing complementary evidence of less redundant strategies.

\begin{table}[h]
\centering
\small
\begin{tabular}{lc}
\toprule
Configuration & Accuracy \\
\midrule
Behavior-only + direct rewriting & 0.86 \\
Dual-view + direct rewriting & 0.90 \\
Dual-view + staged generation & \textbf{0.93} \\
\bottomrule
\end{tabular}
\caption{Component ablation on ETHOS using GPT-5.4-mini.}
\label{tab:component_ablation}
\end{table}

\begin{table*}[h]
\centering
\small
\begin{tabular}{lccc}
\toprule
Generation method & Pairwise F1 $\downarrow$ & Semantic Similarity $\downarrow$ & Strategic diversity $\uparrow$\\
\midrule
Direct reflection rewriting & 0.68 & 0.89 & 1.5\\
Staged generation & \textbf{0.32} & \textbf{0.76} & \textbf{2.1}\\
\bottomrule
\end{tabular}
\caption{Candidate diversity on ETHOS using GPT-5.4-mini. We report average pairwise F1, embedding cosine similarity, and LLM-judged strategic diversity on a 0--3 scale. Lower overlap and higher strategic-diversity scores indicate less redundant candidates.}
\label{tab:candidate_diversity}
\end{table*}

\subsection{Surrogate and Optimization Analysis}

\begin{figure}[h]
    \scalebox{0.38}{\includegraphics{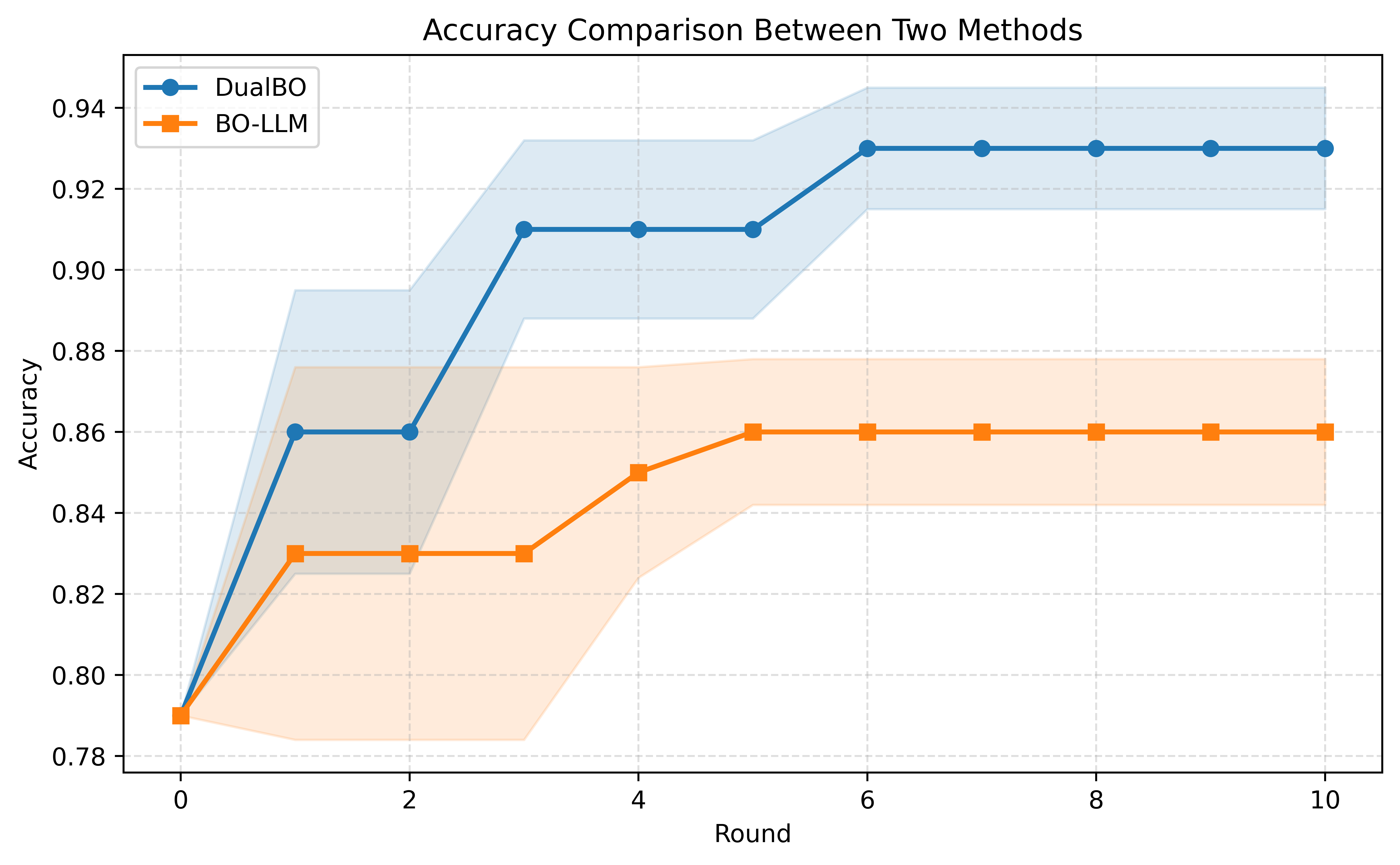}}
    \caption{Accuracy and surrogate variance of the best-so-far prompt at every round}
    \label{fig:round_comparison}
\end{figure}

Table~\ref{tab:surrogate_variance} reports average candidate-pool posterior variance. DualBO has lower variance than BO-LLM in all reported settings. The largest differences occur in Round 1, supporting the use of semantic similarity when behavioral observations are sparse.
Figure ~\ref{fig:round_comparison} also shows that with the combination of behavior and semantic representations, the surrogate estimation has lower variance leading to more consistent result especially at early rounds of evaluation.

The remaining ablations are summarized in Table~\ref{tab:other_ablations}. The linear transition achieves an accuracy of $0.93$, compared with $0.89$ and $0.90$ for fixed behavioral weights of $0.5$ and $0.2$, respectively. This suggests that gradually shifting from semantic similarity to behavioral evidence is more effective than keeping their relative importance constant. On ETHOS, $T_0=8$ achieves $0.93 \pm 0.02$, compared with $0.91 \pm 0.02$ for $T_0=4$, favoring the slower transition in this setting. Semantic embedding size has little effect: dimensions of 256, 512, and 1024 obtain similar accuracies. Thompson Sampling also outperforms UCB, improving ETHOS accuracy from $0.87$ to $0.91$; this may reflect more effective exploration when early posterior uncertainty is high. Finally, we also tested against the random candidate selection whereas at the selection stage we randomly select a prompt instead of using the BO surrogate, we observe DualBO achieves $0.93$ accuracy compared with $0.80$ for random search, confirming that the improvement does not come only from the generated candidate pool and that surrogate-based prompt selection provides substantial additional value. A further ETHOS experiment with GPT-5.4-mini compares DualBO with greedy selection by validation accuracy. Direct accuracy-based selection achieves $0.90 \pm 0.03$, versus $0.93 \pm 0.02$ for DualBO, suggesting a benefit beyond both random selection and direct validation scoring. The kernel choice between RBF and Mat\'ern ($\nu = 2.5$) also has little effect.

\begin{table*}[h]
\centering
\setlength{\tabcolsep}{5pt}
\begin{tabular}{lllccc}
\toprule
Model & Dataset & Method & Round 1 & Round 4 & Round 6 \\
\midrule
\multirow{4}{*}{GPT-5.4-mini}
& \multirow{2}{*}{ETHOS}
& DualBO & 0.035 & 0.022 & 0.015 \\
& & BO-LLM & 0.046 & 0.026 & 0.018 \\
\cmidrule(lr){2-6}
& \multirow{2}{*}{HotpotQA}
& DualBO & 0.122 & 0.081 & 0.066 \\
& & BO-LLM & 0.185 & 0.133 & 0.074 \\
\midrule
\multirow{4}{*}{DeepSeek-V3.2}
& \multirow{2}{*}{ETHOS}
& DualBO & 0.081 & 0.053 & 0.032 \\
& & BO-LLM & 0.127 & 0.076 & 0.049 \\
\cmidrule(lr){2-6}
& \multirow{2}{*}{HotpotQA}
& DualBO & 0.242 & 0.154 & 0.086 \\
& & BO-LLM & 0.367 & 0.195 & 0.103 \\
\bottomrule
\end{tabular}
\caption{Average surrogate posterior variance at representative rounds.}
\label{tab:surrogate_variance}
\end{table*}

\begin{table}[t]
\centering
\small
\setlength{\tabcolsep}{4pt}
\begin{tabular}{llc}
\toprule
Ablation & Setting & Result \\
\midrule
\multirow{3}{*}{Weighting}
& Linear transition & \textbf{0.93 $\pm$ 0.02} \\
& Fixed $\lambda=0.5$ & 0.89 $\pm$ 0.02 \\
& Fixed $\lambda=0.2$ & 0.90 $\pm$ 0.02 \\
\midrule
\multirow{2}{*}{Transition}
& $T_0=4$ & 0.91 $\pm$ 0.02 \\
& $T_0=8$ & \textbf{0.93 $\pm$ 0.02} \\
\midrule
\multirow{3}{*}{Embedding size}
& 256 & 0.91 $\pm$ 0.02 \\
& 512 & 0.92 $\pm$ 0.02 \\
& 1024 & 0.92 $\pm$ 0.01 \\
\midrule
\multirow{2}{*}{Acquisition}
& UCB & 0.87 $\pm$ 0.02 \\
& Thompson Sampling & \textbf{0.91 $\pm$ 0.02} \\
\midrule
\multirow{3}{*}{Selection}
& Random & 0.80 $\pm$ 0.03 \\
& Validation accuracy & 0.90 $\pm$ 0.03 \\
& DualBO & \textbf{0.93 $\pm$ 0.02} \\
\midrule
\multirow{2}{*}{Kernel}
& RBF & \textbf{0.91 $\pm$ 0.02} \\
& Mat\'ern ($\nu=2.5$) & 0.89 $\pm$ 0.02 \\
\bottomrule
\end{tabular}
\caption{Additional ablations on ETHOS using GPT-5.4-mini.}
\label{tab:other_ablations}
\end{table}

\subsection{Sample Efficiency and Model Call Analysis}

Beyond final performance, prompt optimization methods differ substantially in query cost. Table~\ref{tab:model_calls} reports the total number of model calls required by each baseline under the same experiment setting. BO-style methods are more sample-efficient because they evaluate all candidate prompts only on the small control subset, and query the optimization subset only for the selected prompt. In contrast, reflection-based methods such as ProTeGi evaluate every candidate on the full optimization subset at every round.

\begin{table}[t]
\centering
\begin{tabular}{lc}
\toprule
Method & \# Model Calls \\
\midrule
Reflexion & 12342 \\
ProTeGi & 12261 \\
SemBO & 5978 \\
BO-LLM & 5894 \\
DualBO & 5947 \\
\bottomrule
\end{tabular}
\caption{Number of model calls by different methods}
\label{tab:model_calls}
\end{table}

Concretely, let the controlled minibatch size be $V=64$, the evaluation size be $E=256$, the number of rounds be $R=10$, and the number of candidates per round be $C=5$. Reflection-style methods evaluate every candidate on the full evaluation set at each round, yielding a total cost of
\begin{equation}
E \times C \times R = 256 \times 5 \times 10 = 12800 \mbox{ model calls.} \label{eqn:calls1}
\end{equation}

By contrast, the BO-style framework evaluates all candidates only on the smaller controlled minibatch and evaluates the full evaluation set only for the selected prompt. The total cost is therefore
\begin{align}
&(V \times C \times R) + (E \times 1 \times R) \nonumber \\
&= (64 \times 5 \times 10) + (256 \times 10) \nonumber \\
&= 5760 \mbox{ model calls.} \label{eqn:calls2}
\end{align}

This shows that BO-style prompt optimization can achieve substantially higher sample efficiency than reflection-based search under the same settings, and the gap would increase with larger evaluation size. Note that the numbers in Table \ref{tab:model_calls} do not match the previous estimates (Eqs.~\ref{eqn:calls1} and \ref{eqn:calls2}) since some samples are filtered due to safety limitation of API calls and we take the prompt generation and semantic embedding calls into account.

\section{Conclusion}
\vspace{-1mm}
We presented \textbf{DualBO}, a black-box prompt-search framework that jointly addresses candidate-space coverage and surrogate reliability. To improve candidate-space coverage, DualBO uses staged strategy-oriented generation. By separating the proposal of high-level rewriting strategies from their instantiation into concrete prompts, the generator produces candidates with substantially lower lexical overlap than direct reflection rewriting. The average pairwise F1 decreases from 0.68 to 0.32, indicating that the optimizer is exposed to a broader and less redundant set of prompt alternatives. To improve selection within this candidate space, DualBO combines behavioral correctness vectors with semantic prompt embeddings in a unified GP surrogate. The behavioral view aligns similarity with downstream task performance, while the semantic view provides a smoother signal when minibatch-based observations are sparse.

Taken together, our results suggest that broad candidate-space construction and reliable surrogate-based selection are complementary components of efficient black-box prompt search.

\section*{Limitations}

DualBO remains a candidate-based prompt optimizer. Although staged strategy-oriented generation reduces candidate redundancy, it does not guarantee coverage of the globally strongest prompt family. The strategies are generated by an LLM and may omit useful directions, produce overlapping concepts despite different wording, or depend on the quality of the supplied reflection examples. Lexical and semantic overlap are incomplete proxies for functional diversity, while our additional LLM as judge evaluation remains model dependent and does not directly measure behavioral differences. Future work could combine lexical, semantic, behavioral, and cross-round diversity measures or adaptively request new strategies when candidate redundancy is high.

The linear transition between semantic and behavioral kernels is heuristic. Our ablations favor the linear schedule over the tested fixed weights and $T_0=8$ over $T_0=4$ on ETHOS, but do not establish general optimality. Adaptive weighting based on posterior uncertainty, kernel marginal likelihood, or validation performance may provide a more principled alternative.

\section*{Acknowledgments}

We thank Manulife for funding and for practical guidance that helped shape this research. Resources
used in preparing this research were provided, in part, by the Province of Ontario, the Government of Canada
through CIFAR, companies sponsoring the Vector Institute \url{https://vectorinstitute.ai/partnerships/
current-partners/}, the Natural Sciences and Engineering Council of Canada and a grant from IITP \&
MSIT of Korea (No. RS-2024-00457882, AI Research Hub Project).

\bibliography{custom}

\appendix
\section{Compute Access \& Additional Experimental Settings}
The backbone models used are GPT-5.4-mini and DeepSeek-V3.2, accessed via API using the OpenAI SDK through an enterprise cloud endpoint.

For all experiments, we use the same model for both downstream evaluation and candidate generation. We also generate 5 candidates every round and entire optimization is 10 rounds. At every round we collect 3 (8 for MMLU-Pro) reflection examples as part of the input to the prompt generation module. These settings are consistent among all the baselines.

For DualBO and SemBO, the semantic embedding is encoded by text-embedding-3-small model from OpenAI. The size of semantic embedding is 512, the length scale is 4 and transition Parameter $T_0$ is 8. We selected length scales and $T0$ using a small pilot run on the development split and kept them fixed across datasets and models.

\begin{table}[h]
\centering
\begin{tabular}{ll}
\toprule
\textbf{Hyperparameter} & \textbf{Value} \\
\midrule
Semantic embedding dimension & 512 \\
kernel length scale $\ell$ & 4 \\
Transition parameter $T_0$ & 8 \\
Candidate prompts per round & 5 \\
Optimization rounds & 10 \\
Control minibatch size $|B_{\mathrm{GP}}|$ & 64 \\
Evaluation subset size $|B_{\alpha}|$ & 256 \\
\bottomrule
\end{tabular}
\caption{Hyperparameter settings. The BO-LLM does not use semantic embedding and reflection-based methods do not use $|B_{\mathrm{GP}}|$. All the other parameters are the same across all baselines}
\label{tab:hyperparameters}
\end{table}

\section{DualBO Algorithm}

The complete DualBO algorithm is presented in Algorithm~\ref{app:dual_view_alg}.

\begin{algorithm}[]
\caption{Semantics-Behavior Coupled Bayesian Optimization for Prompt Search}
\label{app:dual_view_alg}
\begin{algorithmic}[1]
\Require Seed prompt set $\mathcal{P}_0$, control minibatch $B_{\mathrm{GP}}$, evaluation minibatch $B_{\alpha}$, total rounds $T$
\Ensure Best prompt found during search

\State \textbf{Initialize} observation set $\mathcal{D}_0 \gets \emptyset$

\ForAll{$p \in \mathcal{P}_0$}
    \State Compute semantic embedding $z_p^{\mathrm{sem}} \gets \mathrm{Encode}_{\mathrm{sem}}(p)$
    \State Compute behavioral embedding $z_p^{\mathrm{beh}} \gets \mathrm{EvaluateOnControl}(p, B_{\mathrm{GP}})$
    \State Evaluate prompt performance $a(p) \gets \mathrm{EvaluateOnTask}(p, B_{\alpha})$
    \State $\mathcal{R}_t \gets$ \text{Reflection Examples from the evaluation}
    \State $\mathcal{D}_0 \gets \mathcal{D}_0 \cup \{(p, z_p^{\mathrm{sem}}, z_p^{\mathrm{beh}}, a(p))\}$
\EndFor

\For{$t = 1$ to $T$}
    \State Fit dual-view GP surrogate on $\mathcal{D}_{t-1}$
    \Statex \hspace{\algorithmicindent} with kernel
    \[
    \begin{aligned}
    k_t(p_i,p_j)
    &=
    \lambda_t \, k_{\mathrm{beh}}\!\left(z_{p_i}^{\mathrm{beh}}, z_{p_j}^{\mathrm{beh}}\right) \\
    &\quad + (1-\lambda_t)\, k_{\mathrm{sem}}\!\left(z_{p_i}^{\mathrm{sem}}, z_{p_j}^{\mathrm{sem}}\right)
    \end{aligned}
    \]
    \State Generate rewriting strategies and instantiate one prompt for each strategy
    $$
    \begin{aligned}
    &\mathcal{S}_t \gets \mathrm{ProposeStrategies}
    (\mathcal{D}_{t-1}, \mathcal{R}_t) \\
    &\mathcal{C}_t \gets \mathrm{InstantiateStrategies} (\mathcal{S}_t,\mathcal{D}_{t-1},\mathcal{R}_t)
    \end{aligned}
    $$
    \ForAll{$p \in \mathcal{C}_t$}
        \State Compute semantic embedding $z_p^{\mathrm{sem}} \gets \mathrm{Encode}_{\mathrm{sem}}(p)$
        \State Compute behavioral embedding $z_p^{\mathrm{beh}} \gets \mathrm{EvaluateOnControl}(p, B_{\mathrm{GP}})$
    \EndFor
    
    \State Sample a function $\tilde{f}_t \sim p(f \mid \mathcal{D}_{t-1})$
    \State Select next prompt
    \[
    p_t \gets \arg\max_{p \in \mathcal{C}_t} \tilde{f}_t(p)
    \]
    
    \State Evaluate selected prompt on $B_{\alpha}$
    \[
    a_t \gets \mathrm{EvaluateOnTask}(p_t, B_{\alpha})
    \]
    
    \State Update observation set
    \[
    \mathcal{D}_t \gets \mathcal{D}_{t-1} \cup \{(p_t, z_{p_t}^{\mathrm{sem}}, z_{p_t}^{\mathrm{beh}}, a_t)\}
    \]
\EndFor

\State \Return $\arg\max_{(p,z^{\mathrm{sem}},z^{\mathrm{beh}},a)\in \mathcal{D}_T} a$
\end{algorithmic}
\end{algorithm}

\section{Prompt Examples}
\subsection{Staged candidate generation}
\label{app:prompt_ex}
Below is a detailed example of the staged candidate generation for the HotpotQA task:

\begin{itemize}[noitemsep, topsep=2pt]
    \item \textbf{Original Prompt:} "Answer the question using the provided context only. Return just the final answer phrase, with no explanation."
    
    \item \textbf{Stage 1 Prompt:} You are a reflection model improving a question-answering prompt. \{Task Description\} ... \{Output requirement\} ... \{Reflection examples\} ... Propose 5 distinct rewriting strategies for improving the current prompt. Each strategy should be short, concrete, and describe a different rewrite direction, such as tightening the decision rule, emphasizing edge cases, simplifying wording, adding ambiguity handling, or changing the reasoning order. Return ONLY valid JSON:\{"strategies": [strategy 1, strategy 2, ...]\}"
    
    \item \textbf{Stage 1 Response:} \{strategies:["Require extracting the exact answer span from the relevant passage before responding; do not infer from partial name matching or general knowledge.", "Add a rule to prefer the entity explicitly described in context over similarly named or related people, especially when multiple names share a first name or surname.", "In location-style questions, answer with the broader location stated in the passage if the clue asks for where something is from or associated with, not the specific city unless asked.", "For ‘known for’ or ‘style/type of art’ questions, return only the named style/type present in context and ignore descriptive modifiers or unrelated context details.", "Order reasoning as: identify the target entity, locate the sentence with the answer, copy the minimal exact phrase, and only then format the final JSON answer."]\}

    \item \textbf{Stage 2 Prompt:} You are a reflection model improving a question-answering prompt. \{Task Description\} ... \{Output requirement\} ... \{Reflection examples\} ... Generate one improved prompt candidate for each rewriting strategy below. \{Response from Stage 1\} ... \{Requirements\} ... Return ONLY valid JSON:\{"prompts": ["prompt 1", "prompt 2", ...]\}"
    
    \item \textbf{Stage 2 Response:} {"prompts":["Use only the provided context passages to answer the question. First, find the single passage that directly contains the answer, then copy the exact answer span from that passage. Do not use partial name matching, outside knowledge, or inference from similar entities. Return only the copied answer as JSON under the key"answer".", "Answer the question strictly from the context. If more than one person or entity has a similar name, choose only the one explicitly described by the relevant sentence in the passage. Do not mix details from different entries or rely on shared surnames, first names, or related people. Return the final answer only as JSON with the key "answer".", "Use the context passages only. For questions asking where someone or something is from, associated with, or based in, give the broader location named in the passage rather than a narrower sublocation unless the question explicitly asks for the narrower place. Copy the location phrase exactly from the context and return only JSON under "answer".", "Rely only on the supplied context. For questions about what a group, work, or person is "known for" or the style/type of art involved, return just the named style or type stated in the passage. Ignore descriptive modifiers, extra qualifiers, and unrelated details. Output only the final short answer as JSON under the key "answer".", "Follow this sequence exactly: identify the target entity in the question, locate the sentence in the context that answers it, extract the minimal exact phrase that answers the question, and then format that phrase as the final JSON value. Do not infer beyond the text, and do not add any explanation. Return only {"answer": "..."}."]}

\end{itemize}

\subsection{Strategic Diversity Evaluation}

Below is the prompt we used to use LLM-as-judge for strategic diversity:

You are evaluating the strategic diversity of prompt candidates generated for automatic prompt optimization. Your task is to determine whether two prompt candidates represent genuinely different functional strategies for solving the task.  Focus on differences that could plausibly change model behavior, such as decision rules, reasoning procedures, and use of task information or evidence. Do NOT treat the paraphrasing or stylistic changes alone as evidence of strategic diversity.
    
Score the strategic difference using this scale:

0 = Functionally equivalent. The prompts express essentially the same strategy and differ mainly in wording or presentation.

1 = Minor strategic difference. There is a small functional distinction, but the prompts mostly implement the same approach.

2 = Meaningfully different strategies. The prompts contain clearly different instructions, decision rules, reasoning procedures, or handling of cases that could lead to different model behavior.

3 = Substantially different strategies. The prompts implement clearly distinct approaches or decision procedures and could reasonably produce different behavior on a substantial set of inputs.

Evaluate only the two prompts provided. Do not judge which prompt is better.

\section{Risk Statement}

This work involves prompt optimization on public benchmark datasets. One dataset used in our experiments, ETHOS, may contain offensive, toxic, or otherwise harmful language because it is designed for hate-speech and harmful-content classification. In our experiments, interactions with such content are limited to dataset evaluation and prompt optimization, and model outputs are additionally filtered by API-level safety mechanisms. We do not deploy the resulting prompts in a user-facing setting, and the work is intended only for research purposes. This work is experimental research and does not represent the practices, positions, or views of any specific organization.

\section{Artifacts and Licensing}

Table~\ref{tab:artifacts_license} summarizes the main artifacts used in this work and their corresponding licenses. All usage of datasets and code in this paper is subject to the corresponding license terms.

\begin{table}[h]
\centering
\small
\setlength{\tabcolsep}{6pt}
\renewcommand{\arraystretch}{1.1}
\begin{tabular}{ll}
\toprule
\textbf{Artifact} & \textbf{License} \\
\midrule
Data -- MMLU-Pro & MIT \\
Data -- ETHOS & AGPL-3.0 \\
Data -- ARC & CC-BY-SA-4.0 \\
Data -- HotpotQA & CC-BY-SA-4.0 \\
Baseline Code Implementation & MIT \\
\bottomrule
\end{tabular}
\caption{Artifacts used in this work and their licenses.}
\label{tab:artifacts_license}
\end{table}

\section{AI Usage Statement}

AI assistants were used in a limited supporting role during this project. Specifically, they were used to help with coding assistance, debugging, and proofreading parts of the manuscript. All experimental design, implementation decisions, analysis, and final writing decisions were made and verified by the authors.

\section{How to Compute Surrogate Mean and Variance for the Prompt Candidates}

This section describes how the surrogate mean and variance are computed for each prompt candidate.

\subsection{Notation}
Let:
\begin{itemize}
\item $B_{\mathrm{GP}}$ denote the control subset used to define prompt behavior.
\item $B_{\alpha}$ denote the subset used to evaluate the observed objective value.
\item $p_1, \dots, p_n$ denote the previously observed prompts.
\item $p_*$ denote a new candidate prompt.
\item $m = |B_{\mathrm{GP}}|$ denote the number of control examples.
\item $y_i$ denote the observed accuracy of prompt $p_i$ on $B_{\alpha}$.
\item $b_i \in \mathbb{R}^m$ denote the correctness vector of prompt $p_i$ on $B_{\mathrm{GP}}$.
\end{itemize}

For each example in $B_{\mathrm{GP}}$, the correctness vector is defined entrywise as
\[
b_{i,j} =
\begin{cases}
1, & \text{if prompt } p_i \text{ predicts example } j \text{ correctly},\\
0, & \text{otherwise.}
\end{cases}
\]

\subsection{Compute the Candidate Behavior Vector}
For a new candidate prompt $p_*$, the code first evaluates the prompt on all examples in $B_{\mathrm{GP}}$ and constructs
\[
b_* = [b_{*,1}, b_{*,2}, \dots, b_{*,m}] \in \mathbb{R}^m.
\]

This vector is the behavioral representation of the candidate.

\subsection{Define the Prior Mean Function}

The prior mean of a prompt is taken to be its control-set accuracy on $B_{\mathrm{GP}}$.

For each observed prompt $p_i$,

\[
m_i = \frac{1}{m} \sum_{j=1}^m b_{i,j}.
\]

\subsection{Construct the Baseline Kernel}
In the baseline optimizer, similarity between two prompts is defined through an RBF kernel over their correctness vectors:
\[
k(b_u, b_v) = \exp\left(
-\frac{\|b_u - b_v\|^2}{2\ell^2}
\right),
\]

where $\ell$ is the length scale.
Using the observed prompts $p_1, \dots, p_n$, the training kernel matrix is

\[
K \in \mathbb{R}^{n \times n},
\qquad
K_{ij} = k(b_i, b_j) + \sigma_n^2 \mathbf{1}[i=j],
\]

where $\sigma_n^2$ is the noise term and $\mathbf{1}[i=j]$ is the indicator for diagonal entries.

For the candidate prompt, the cross-kernel vector is

\[
k_* =
\begin{bmatrix}
k(b_*, b_1) \\
k(b_*, b_2) \\
\vdots \\
k(b_*, b_n)
\end{bmatrix}.
\]

\subsection{Form the Training Targets}

The GP uses the observed accuracy on $B_{\alpha}$ as the target:

\[
y =
\begin{bmatrix}
y_1\\
y_2\\
\vdots\\
y_n
\end{bmatrix}.
\]

The prior mean vector over the observed prompts is

\[
m_{\mathrm{train}} =
\begin{bmatrix}
m_1\\
m_2\\
\vdots\\
m_n
\end{bmatrix}.
\]

So the centered target used by the GP is

\[
y - m_{\mathrm{train}}.
\]

\subsection{Compute the Baseline Posterior Mean}

For a single candidate prompt, the surrogate posterior mean is computed as

\[
\mu_* = m_* + k_*^\top K^{-1}(y - m_{\mathrm{train}}).
\]

This has the standard GP form:

\begin{itemize}
\item $m_*$ is the prior mean of the candidate,
\item $K^{-1}(y - m_{\mathrm{train}})$ is the correction inferred from past observations,
\item $k_*^\top$ weights that correction by similarity between the candidate and previous prompts.
\end{itemize}

\subsection{Compute the Baseline Posterior Variance}

The surrogate posterior variance for a single candidate is
\[
\mathrm{Var}(p_*) = k(b_*, b_*) - k_*^\top K^{-1} k_*.
\]

The code then clamps the variance below by a small constant:
\[
\mathrm{Var}(p_*) \leftarrow \max\left(\mathrm{Var}(p_*), 10^{-8}\right).
\]

\subsection{Joint Posterior for Multiple Baseline Candidates}

When the code evaluates all candidates jointly, it uses the multi-candidate GP posterior.

Suppose there are $q$ candidate prompts with behavior vectors
\[
b_*^{(1)}, \dots, b_*^{(q)}.
\]
Define
\[
K_s \in \mathbb{R}^{n \times q},
\qquad
(K_s)_{ij} = k(b_i, b_*^{(j)}),
\]
and
\[
K_{ss} \in \mathbb{R}^{q \times q},
\qquad
(K_{ss})_{ij} = k(b_*^{(i)}, b_*^{(j)}).
\]

The prior mean vector for the candidates is

\[
m_{\mathrm{cand}} =
\begin{bmatrix}
\frac{1}{m}\sum_{r=1}^m b_{*,r}^{(1)} \\
\frac{1}{m}\sum_{r=1}^m b_{*,r}^{(2)} \\
\vdots \\
\frac{1}{m}\sum_{r=1}^m b_{*,r}^{(q)}
\end{bmatrix}.
\]

Then the joint posterior mean vector is
\[
\mu = m_{\mathrm{cand}} + K_s^\top K^{-1}(y - m_{\mathrm{train}}),
\]
and the joint posterior covariance matrix is

\[
\Sigma = K_{ss} - K_s^\top K^{-1} K_s.
\]

We add a small diagonal jitter to $\Sigma$, and for candidate $j$, 

\[
\mathrm{Var}(p_*^{(j)}) = \max(\Sigma_{jj}, 10^{-8}).
\]

\subsection{Dual-View Extension}
In the dual-view optimizer, each prompt has two representations:

\begin{itemize}
\item a behavioral vector $b_i$ on $B_{\mathrm{GP}}$,
\item a semantic embedding $s_i$ obtained from the embedding model.
\end{itemize}

Likewise, each candidate prompt has:
\[
b_*^{(j)}, \qquad s_*^{(j)}.
\]

Two separate RBF kernels are constructed.
The behavioral kernel is
\[
k_{\mathrm{beh}}(b_u, b_v)
=
\exp\left(
-\frac{\|b_u - b_v\|^2}{2\ell_{\mathrm{beh}}^2}
\right),
\]

and the semantic kernel is
\[
k_{\mathrm{sem}}(s_u, s_v)
=
\exp\left(
-\frac{\|s_u - s_v\|^2}{2\ell_{\mathrm{sem}}^2}
\right).
\]

These are linearly combined using $\lambda_t$:
$$
\begin{aligned}
k_{\mathrm{dual}}((b_u,s_u),(b_v,s_v)) &= \lambda_t \, k_{\mathrm{beh}}(b_u,b_v) \\
&+(1-\lambda_t)\, k_{\mathrm{sem}}(s_u,s_v).
\end{aligned}
$$

\subsection{Dual-View Training and Cross Kernels}

The dual-view training kernel is

\[
K = \lambda_t K_{\mathrm{beh}} + (1-\lambda_t)K_{\mathrm{sem}} + \sigma_n^2 I.
\]

Similarly, the observed-to-candidate cross-kernel is
\[
K_s = \lambda_t K_{s,\mathrm{beh}} + (1-\lambda_t)K_{s,\mathrm{sem}},
\]

and the candidate-to-candidate kernel is
\[
K_{ss} =
\lambda_t K_{ss,\mathrm{beh}}
+
(1-\lambda_t)K_{ss,\mathrm{sem}}
+
\epsilon I,
\]
where $\epsilon$ is a small jitter term.

\subsection{Dual-View Posterior Mean and Variance}

Even in the dual-view model, the prior mean is still based only on behavioral control accuracy:
\[
m_{\mathrm{cand},j} = \frac{1}{m}\sum_{r=1}^m b_{*,r}^{(j)}.
\]

The observed targets remain the accuracies on $B_{\alpha}$:
\[
y_i = \text{accuracy of prompt } p_i \text{ on } B_{\alpha}.
\]

Thus the joint posterior mean and covariance in the dual-view case are
\[
\mu = m_{\mathrm{cand}} + K_s^\top K^{-1}(y - m_{\mathrm{train}}),
\]

\[
\Sigma = K_{ss} - K_s^\top K^{-1}K_s.
\]

\end{document}